\documentclass[letterpaper]{article} 
\usepackage[preprint]{aaai2027}
\usepackage[hyphens]{url}  
\usepackage{graphicx} 
\usepackage{natbib}  
\usepackage{caption} 
\usepackage{algorithm}
\usepackage{algorithmic}
\usepackage{amsmath,amssymb}
\usepackage{newfloat}
\usepackage{listings}
\DeclareCaptionStyle{ruled}{labelfont=normalfont,labelsep=colon,strut=off} 
\floatstyle{ruled}
\newfloat{listing}{tb}{lst}{}
\floatname{listing}{Listing}

\usepackage{booktabs}

\usepackage{multirow}
\usepackage{array}

\title{CSA: Training-Free Test-Time Adaptation via Correlation Space Transformation}
\author {
    Chenhao Ding\textsuperscript{\rm 1},
    Jizhou Han\textsuperscript{\rm 4},
    Xin Jin\textsuperscript{\rm 4},
    SongLin Dong\textsuperscript{\rm 2,\rm3}\corresponding, \\
    Qiang Wang\textsuperscript{\rm 4}, 
    Jianchao Zhao\textsuperscript{\rm 4},
    Jiashuo Li\textsuperscript{\rm 4},
    Lixin Xiu\textsuperscript{\rm 1}
}
\affiliations {
    \textsuperscript{\rm 1}The University of Tokyo\\
    \textsuperscript{\rm 2}Shenzhen University of Advanced Technology\\
    \textsuperscript{\rm 3}Guangdong Provincial Key Laboratory of Computility Microelectronics\\
    \textsuperscript{\rm 4}Xi'an Jiaotong University\\

    ding225739@g.ecc.u-tokyo.ac.jp, dongsl@suat-sz.edu.cn\\

}

\begin{document}

\maketitle

\begin{abstract}
This paper aims to address the class-level cross-modal misalignment that limits existing training-free test-time adaptation methods. Existing methods mainly focus on single-modal correction, leaving the class-level correspondence between the two modalities unadapted under distribution shifts. We observe that a residual cross-modal gap persists between visual and textual representations after single-modal adaptation, and that reducing it directly improves recognition. Based on this observation, we propose \textbf{C}orrelation \textbf{S}pace tr\textbf{A}nsformation (\textbf{CSA}), a training-free framework that constructs a target-adaptive cross-modal joint space from category-matched visual-textual statistics. A reliability-aware gating mechanism further adaptively integrates the joint-space predictions with the original CLIP predictions. CSA requires neither backpropagation nor parameter updates. Extensive experiments demonstrate that CSA consistently outperforms existing methods across diverse distribution-shift scenarios while improving both cross-modal alignment and test-time generalization.

\end{abstract}

\section{Introduction}
\label{sec:introduction}
\begin{figure*}[h]
\centerline{\includegraphics[width=1\linewidth]{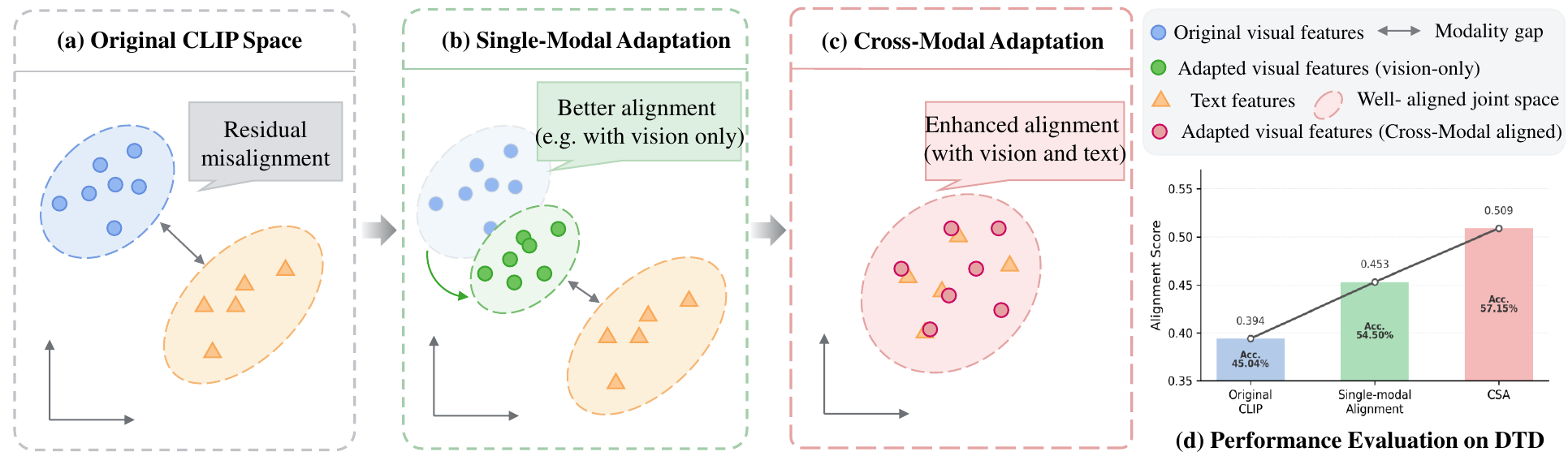}}
\caption{\textbf{Modality gap in CLIP: (a) original misalignment, (b)  Single-Modal adaptation improves clustering but not cross-modal alignment, (c) CSA achieves well-aligned joint space, (d) resulting accuracy gains on DTD. Vision-only adaptation improves
recognition performance but does not fully restore the
class-matched visual--textual structure, motivating explicit
cross-modal alignment.} }
\label{fig:head}
\end{figure*}

Vision-language models (VLMs) such as CLIP~\cite{clip} learn a shared visual--textual space through large-scale image--text contrastive pre-training, enabling strong zero-shot generalization. However, when transferred to downstream tasks, distribution shift between pre-training and deployment often causes notable performance drops~\cite{coop,maple,lpt,rada}. Test-Time Adaptation (TTA)~\cite{tpt,difftpt,tda} has thus emerged as an efficient paradigm requiring neither source data nor target labels.

Mainstream TTA methods fall into two categories: training-based and training-free. The former updates model parameters via gradient-based optimization at test time, incurring high computational and time costs that hinder rapid adaptation. Accordingly, this paper focuses on the training-free TTA setting. Along this line, existing CLIP-based methods are mostly single-modal, primarily adapting to target-domain shifts by updating visual feature statistics~\cite{gs-bias,bca}, constructing visual caches~\cite{BoostAdapter,tda,mstta,soba}, or calibrating prediction distributions in visual space~\cite{mta}, while typically treating textual representations as fixed classifiers.

Although these methods improve the distribution and discriminability of visual representations, CLIP's predictions fundamentally depend on the correspondence between visual features and textual class prototypes, which single-modal adaptation can hardly reach. Vision-only adaptation (e.g., TDA) improves visual discriminability but gradually misaligns the visual class structure from the fixed textual prototypes; text-prior methods (e.g., BCA~\cite{bca}) enrich category semantics yet still use text directly as a classifier, without establishing its correspondence with the online visual structure.

Neither explicitly models nor updates the class-level cross-modal correspondence as the distribution shifts. As shown in Fig.~\ref{fig:head}(a)--(b), the original CLIP exhibits a clear residual gap between visual and textual representations under downstream shift, which single-modal adaptation only partially closes. The key thus lies not in optimizing either side alone, but in jointly aligning the class-level structures of both modalities. However, achieving such alignment in the training-free setting is non-trivial: the alignment mapping cannot be learned through gradient optimization, and the cross-modal correspondence can only be estimated from pseudo-label statistics accumulated over the test stream. Consequently, achieving reliable class-level alignment from online statistics alone constitutes the core challenge of this setting.

To address this challenge, we propose \textbf{C}orrelation \textbf{S}pace tr\textbf{A}nsformation (\textbf{CSA}), a training-free framework that online estimates cross-modal correlations between class-matched prototypes and modulates their influence according to the estimated reliability. Specifically, CSA pairs high-confidence visual prototypes accumulated from the test stream with pre-computed textual prototypes according to their pseudo-classes. It then applies regularized canonical correlation analysis to the resulting class-matched statistics, online deriving a low-dimensional joint space spanned by canonical directions to produce auxiliary predictions. The contribution of these predictions is adaptively regulated using reliability quantified by the canonical correlation coefficients, such that they are reinforced only when the cross-modal correlation is sufficiently strong, while the cache-enhanced CLIP prediction is always retained as an anchor. Unlike vision-centric methods that treat textual prototypes as fixed classifiers, CSA explicitly models and online updates class-level correspondences between the two modalities. Both the alignment mapping and its contribution strength are derived in closed form from accumulated statistics and involve no trainable parameters, enabling cross-modal alignment without gradient computation or parameter updates.

To quantitatively validate this motivation, we conduct a multimodal similarity analysis to examine the quality of cross-modal alignment under different adaptation strategies. As shown in Fig.~\ref{fig:head}(d), the cross-modal alignment metric defined in Eq.~\eqref{eq:motivating_score} increases from (0.394) for the original CLIP to (0.453) with visual-only adaptation, and further to (0.509) with explicit cross-modal alignment. Classification accuracy concomitantly increases from (45.04\%) to (57.15\%). These results demonstrate that stronger cross-modal alignment directly corresponds to better recognition performance, confirming that explicit bimodal alignment is crucial for improving adaptation performance in the training-free setting.

Our contributions are summarized as follows:
\begin{itemize}
\item We identify class-level cross-modal misalignment as a key limitation of existing training-free TTA, motivating joint visual–textual alignment under distribution shifts.

\item We propose CSA, which applies regularized canonical correlation analysis to online visual prototypes and pre-computed textual prototypes, enabling class-level alignment without gradients or parameter updates.

\item We develop a reliability-aware gating mechanism that adaptively integrates correlation-space predictions with cache-enhanced CLIP outputs based on cross-modal correlation.

\item CSA outperforms the strongest baselines by up to \(2.60\) percentage points on cross-dataset and OOD benchmarkswhile achieving \(2.68\times\) the throughput of BoostAdapter and over \(100\times\) that of TPT.  
\end{itemize}
\section{Related Works}

\textbf{Vision-Language Models.} In recent years, vision-language models (VLMs), such as CLIP~\cite{clip}, BLIP~\cite{BLIP}, and FILIP~\cite{filip}, have achieved remarkable zero-shot generalization by learning cross-modal representations from large-scale image-text data. Among them, CLIP maps visual and textual representations into a unified semantic space through image-text contrastive learning, enabling strong cross-task transferability. Although subsequent studies have further advanced the pre-training capability of VLMs, semantic discrepancies between visual and textual representations may still exist under distribution shifts~\cite{clip_adapter,ncgcd,algcd}. Therefore, how to further uncover and exploit the latent cross-modal semantic relationships in VLMs remains an important problem for improving model adaptation.

\noindent\textbf{Test-time Adaptation.} Test-time adaptation~(TTA) aims to adapt models to distribution shifts without accessing source-domain data or target-domain labels. Recently, TTA methods have been extended to vision-language models~\cite{tpt,difftpt,tda}, improving CLIP’s target-domain adaptation ability through strategies such as entropy minimization~\cite{tpt,difftpt}, visual prompt optimization~\cite{histpt}, feature statistics modeling~\cite{bca,gs-bias}, and test sample utilization~\cite{tda,BoostAdapter,mstta,soba}. However, existing CLIP-based TTA approaches mainly focus on adapting the visual modality,  while typically treating textual representations as fixed classifiers. Although these methods have achieved promising results, the potential shared semantic structures between visual and textual representations remain underexplored. In contrast, our work explores a training-free cross-modal alignment strategy that explicitly leverages vision-language relationships to improve VLM adaptation under distribution shifts.
\section{Method}
\label{sec:method}

\begin{figure*}[t]
    \centering
    \includegraphics[width=\linewidth]{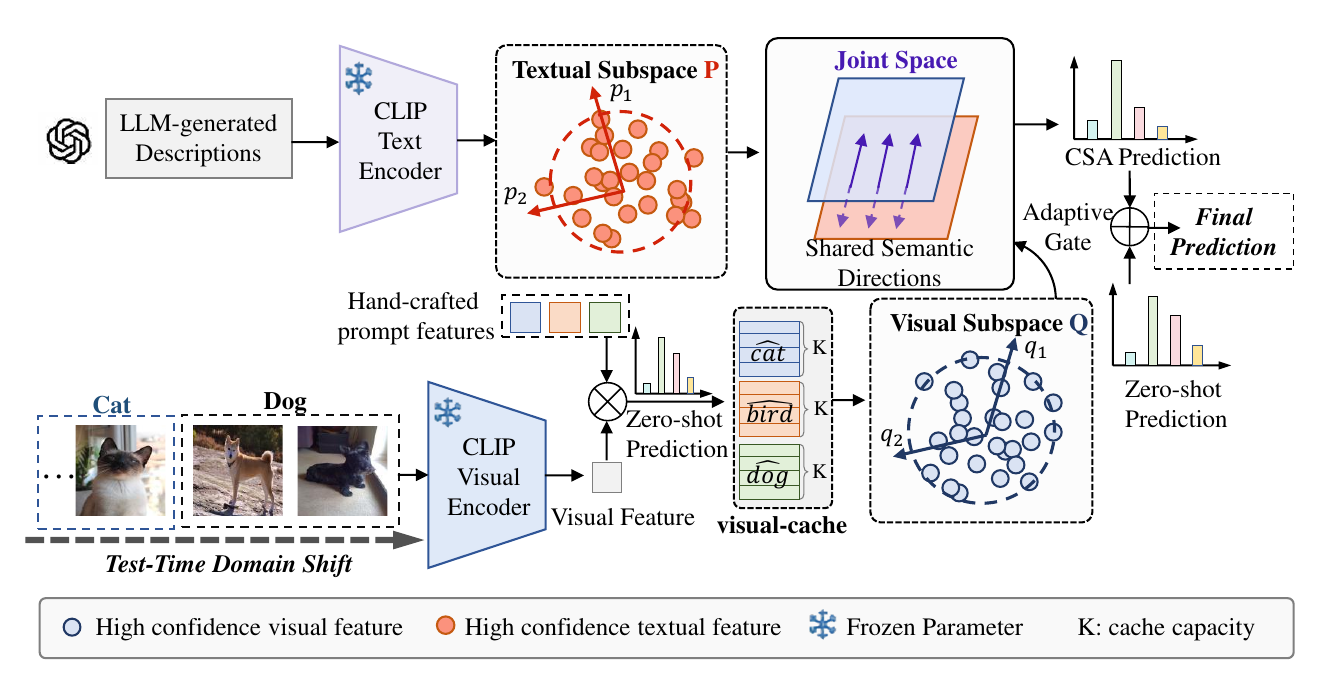}
    \caption{
    \textbf{Overview of the proposed Cross-modal Semantic Alignment (CSA)
    framework.}
    CSA discovers shared semantic directions from visual and textual
    subspaces and injects them into cache-enhanced predictions through
    consistency-aware gating.
    }
    \label{fig:main}
\end{figure*}
Given an unlabeled test stream \(\{x_t\}_{t=1}^{T}\), CSA constructs
class-matched visual and textual prototypes and employs regularized CCA to project both modalities into a shared joint space. The resulting joint-space prediction is adaptively incorporated into the
cache-enhanced CLIP prediction according to cross-modal consistency.
CSA requires neither source data nor parameter updates or gradient-based optimization. An overview is shown in Fig.~\ref{fig:main}.

\subsection{Motivating Analysis}
\label{sec:motivation}

Although CLIP maps visual and textual representations into a shared embedding space, distribution shifts may introduce class-level structural discrepancies between the two modalities. Moreover, existing vision-only adaptation mainly refines target-domain visual representations and does not explicitly improve the consistency with the textual class structure.

To examine this phenomenon, we conduct a post-hoc diagnostic analysis using class-matched visual and textual prototypes. Let \(\mathbf a_c^v\) and \(\mathbf a_c^{\mathrm{txt}}\) denote the normalized prototypes of class \(c\) in the representation space being evaluated. For CLIP and vision-only adaptation, the prototypes are constructed in the original CLIP space; for CSA, they are projected into the learned joint space. We define the score as:
\begin{equation}
\mathcal S_{\mathrm{CM}}=\frac{1}{C}\sum_{c=1}^{C}\cos\!\left(\mathbf a_c^v,\mathbf a_c^{\mathrm{txt}}\right)-\frac{1}{C(C-1)}\sum_{c\neq j}\cos\!\left(\mathbf a_c^v,\mathbf a_j^{\mathrm{txt}}\right).
\label{eq:motivating_score}
\end{equation}

The first term measures the similarity between matched visual--textual
categories, whereas the second accounts for similarities between mismatched categories. A larger score therefore indicates a more discriminative class-level cross-modal structure.

As illustrated in Fig.~\ref{fig:head}, the original CLIP representation exhibits a noticeable residual cross-modal gap under distribution shift. Vision-only adaptation improves visual discrimination but leaves part of this discrepancy unresolved. In contrast, projecting class-matched visual and textual prototypes into a learned joint space yields a more consistent cross-modal structure and is accompanied by improved recognition performance. This observation motivates CSA to explicitly learn a class-aware visual--text joint space during test-time adaptation. Target labels are used only for this post-hoc diagnostic analysis and are never accessed by CSA.

\subsection{Preliminaries}
\label{sec:preliminaries}

\paragraph{CLIP.}
CLIP~\cite{clip} performs zero-shot classification using a frozen visual encoder \(E_v(\theta_v)\) and a frozen text encoder \(E_t(\theta_t)\). Given a test image \(x_t\), its normalized visual feature is \(\mathbf f_t=\operatorname{Norm}(E_v(x_t;\theta_v))\in\mathbb R^D\). For \(C\) categories, each class name is inserted into a hand-crafted prompt and encoded into a normalized textual prototype. These prototypes form
\(\mathbf W^{\mathrm{prom}}=[\mathbf w_1,\ldots,\mathbf w_C]^\top\in\mathbb R^{C\times D}\). The zero-shot logit and probability for class \(c\) are:
\begin{equation}
l_{t,c}^{\mathrm{zs}}=\frac{\cos(\mathbf f_t,\mathbf w_c)}{\tau_{\mathrm{clip}}},\qquad p_{t,c}^{\mathrm{zs}}=\frac{\exp(l_{t,c}^{\mathrm{zs}})}{\sum_{j=1}^{C}\exp(l_{t,j}^{\mathrm{zs}})}.
\label{eq:clip_prediction}
\end{equation}

The corresponding pseudo-label is \(\hat y_t=\arg\max_c p_{t,c}^{\mathrm{zs}}\), and its predictive entropy is
\(H_t= \sum_{c=1}^{C}p_{t,c}^{\mathrm{zs}}\log(p_{t,c}^{\mathrm{zs}})\).

\paragraph{Cache-Based Visual Modality.}
Following TDA~\cite{tda}, we maintain a class-wise visual cache
\(\mathcal M_c\) with a capacity of \(K\) for each class \(c\). Test features are inserted according to their CLIP pseudo-labels; when
\(|\mathcal M_c|>K\), the entry with the highest predictive entropy is
discarded. Let \(\{\mathbf f_i\}_{i=1}^{N_t}\) denote the cached features and let \(y_{i,c}\) be the class-\(c\) entry of the associated one-hot pseudo-label. The cache-induced logit is:
\begin{equation}
l_{t,c}^{\mathrm{cache}}=\alpha\sum_{i=1}^{N_t}\exp\!\left[-\beta\left(1-\mathbf f_t^\top\mathbf f_i\right)\right]y_{i,c},
\label{eq:cache_logit}
\end{equation}
where \(\alpha\) controls the cache contribution and \(\beta\) determines the sharpness of the similarity kernel. The cache-enhanced base logit is:
\begin{equation}
l_{t,c}^{\mathrm{base}}=l_{t,c}^{\mathrm{zs}}+l_{t,c}^{\mathrm{cache}}.
\label{eq:base_logit}
\end{equation}

Although the cache progressively captures the target-domain visual
distribution, it does not explicitly exploit class-matched textual structure.

\subsection{Class-Matched Visual--Text Joint Space}
\label{sec:joint_space}

Let \(\mathcal C_t=\{c:|\mathcal M_c|>0\}\) denote the classes currently represented in the online cache and let \(C_t=|\mathcal C_t|\). For each \(c\in\mathcal C_t\), we compute the normalized visual prototype and textual prototype as:
\begin{equation}
\boldsymbol\mu_c^v=\operatorname{Norm}\!\left(\frac{1}{|\mathcal M_c|}\sum_{\mathbf f_i\in\mathcal M_c}\mathbf f_i\right),\quad \boldsymbol\tau_c=\operatorname{Norm}\!\left(\frac{1}{L}\sum_{j=1}^{L}\mathbf x_{c,j}^{\mathrm{txt}}\right),
\label{eq:joint_class_prototypes}
\end{equation}
where \(\mathbf x_{c,j}^{\mathrm{txt}}\) is the CLIP text embedding of the \(j\)-th augmented description for class \(c\). The textual embeddings are pre-computed and remain fixed throughout adaptation. We arrange the centered prototypes in the same class order:
\begin{equation}
\mathbf X_t^v=[\boldsymbol\mu_c^v-\bar{\boldsymbol\mu}_t^v]_{c\in\mathcal C_t},\quad \mathbf X_t^{\mathrm{txt}}=[\boldsymbol\tau_c-\bar{\boldsymbol\tau}_t]_{c\in\mathcal C_t}\in\mathbb R^{D\times C_t}.
\label{eq:joint_matched_prototypes}
\end{equation}

Their regularized modality-specific and class-matched cross-modal covariance matrices are:
\begin{equation}
\begin{aligned}
\boldsymbol\Sigma_t^{vv}
&=
\frac{\mathbf X_t^v(\mathbf X_t^v)^\top}{C_t-1}
+\lambda\mathbf I_D,\\
\boldsymbol\Sigma_t^{tt}
&=
\frac{\mathbf X_t^{\mathrm{txt}}
(\mathbf X_t^{\mathrm{txt}})^\top}{C_t-1}
+\lambda\mathbf I_D,\\
\boldsymbol\Sigma_t^{vt}
&=
\frac{\mathbf X_t^v
(\mathbf X_t^{\mathrm{txt}})^\top}{C_t-1},
\end{aligned}
\label{eq:joint_covariances}
\end{equation}
where \(\lambda\) is a fixed ridge coefficient used only for numerical
stability. Unlike the previous independent-subspace construction,
\(\boldsymbol\Sigma_t^{vt}\) explicitly associates the visual and textual prototypes of the same pseudo-class.

We perform regularized CCA~\cite{cca} on the class-matched statistics:
\begin{equation}
(\boldsymbol\Sigma_t^{vv})^{-1/2}\boldsymbol\Sigma_t^{vt}(\boldsymbol\Sigma_t^{tt})^{-1/2}=\mathbf U_t\boldsymbol\rho_t\mathbf V_t^\top,
\label{eq:joint_cca}
\end{equation}
where \(\boldsymbol\rho_t=\operatorname{diag}(\rho_{t,1},\ldots,\rho_{t,r_t})\)
contains the top canonical correlations and
\(r_t=\min(r,C_t-1,D)\). The visual and textual canonical subspaces, shown as \(\mathbf Q\) and \(\mathbf P\) in Fig.~\ref{fig:main}, are:
\begin{equation}
\mathbf Q_t=(\boldsymbol\Sigma_t^{vv})^{-1/2}\mathbf U_t,\quad \mathbf P_t=(\boldsymbol\Sigma_t^{tt})^{-1/2}\mathbf V_t\in\mathbb R^{D\times r_t}.
\label{eq:joint_projection_bases}
\end{equation}

They satisfy \(\mathbf Q_t^\top\boldsymbol\Sigma_t^{vt}\mathbf P_t=\boldsymbol\rho_t\), so their paired coordinates form the shared cross-modal correlation directions illustrated in the Joint Space of Fig.~\ref{fig:main}.

Given a visual or textual feature, we obtain its representation in the learned joint space as:
\begin{equation}
\begin{aligned}
\boldsymbol\phi_t^v(\mathbf z)
&=
\operatorname{Norm}\!\left(
\boldsymbol\rho_t^{1/2}
\mathbf Q_t^\top
(\mathbf z-\bar{\boldsymbol\mu}_t^v)
\right),\\
\boldsymbol\phi_t^{\mathrm{txt}}(\mathbf z)
&=
\operatorname{Norm}\!\left(
\boldsymbol\rho_t^{1/2}
\mathbf P_t^\top
(\mathbf z-\bar{\boldsymbol\tau}_t)
\right).
\end{aligned}
\label{eq:joint_embeddings}
\end{equation}

Both mappings produce \(r_t\)-dimensional vectors in the same coordinate system, while \(\boldsymbol\rho_t^{1/2}\) emphasizes directions that are reliably shared across modalities. Thus, CSA never compares a subspace coordinate directly with an original-space CLIP feature.

\subsection{Consistency-Aware Joint Prediction}
\label{sec:joint_prediction}

For each non-empty class cache, we combine its visual and textual embeddings to construct a joint class prototype:
\begin{equation}
\boldsymbol\nu_{t,c}=\operatorname{Norm}\!\left(\boldsymbol\phi_t^v(\boldsymbol\mu_c^v)+\boldsymbol\phi_t^{\mathrm{txt}}(\boldsymbol\tau_c)\right).
\label{eq:joint_class_prototype}
\end{equation}

The CSA correction logit is computed entirely in the learned joint space:
\begin{equation}
l_{t,c}^{\mathrm{CSA}}=\alpha_{\mathrm{CSA}}\boldsymbol\phi_t^v(\mathbf f_t)^\top\boldsymbol\nu_{t,c}.
\label{eq:joint_csa_logit}
\end{equation}

\begin{table*}[t]
\centering
\small
\setlength{\tabcolsep}{2pt}
{
\begin{tabular}{lccccccccccc}
\toprule
Method & Aircraft & Caltech101 & Flowers102 & OxfordPets & EuroSAT & SUN397 & UCF101 & Stanford Cars & DTD & Food101 & Average \\
\midrule
CLIP & 23.22 & 93.55 & 66.99 & 86.92 & 50.42 & 65.63 & 65.16 & 66.11 & 45.04 & 82.86 & 64.59 \\
CuPL & \underline{28.98} & 94.24 & \underline{75.92} & \underline{91.47} & -- & 67.38 & 67.80 & 66.92 & \textbf{58.22} & 86.39 & -- \\
TPT & 24.78 & 94.16 & 68.98 & 87.79 & 42.44 & 65.50 & 68.04 & 66.87 & 47.75 & 84.67 & 65.10 \\
DPE & 28.95 & 94.81 & 75.07 & 91.14 & 55.79 & \underline{70.07} & 70.44 & 67.31 & 54.20 & 86.17 & \underline{69.40} \\
HisTPT & 26.90 & 94.50 & 71.20 & 89.10 & 49.70 & 67.20 & 70.10 & 69.20 & 48.90 & \textbf{89.30} & 67.61 \\
Gs-Bias & 26.49 & 94.60 & 71.94 & 90.38 & 52.42 & 67.40 & 67.59 & 67.33 & 46.10 & 86.09 & 67.03 \\
\midrule
TDA\(\dagger\) & 23.91 & 94.24 & 71.42 & 88.63 & 58.00 & 67.62 & 70.66 & 67.28 & 47.40 & 86.14 & 67.53 \\
MTA\(\dagger\) & 25.20 & 94.21 & 68.06 & 88.24 & 45.36 & 66.60 & 68.69 & 68.47 & 45.90 & 85.00 & 65.58 \\
BoostAdapter\(\dagger\) & 27.45 & 94.77 & 71.66 & 89.51 & 61.22 & 68.09 & 71.93 & \underline{69.30} & 45.69 & 87.17 & 68.68 \\
TPS\(\dagger\) & 26.34 & \underline{95.09} & 71.54 & 87.35 & 44.48 & 68.98 & 71.00 & 69.06 & 50.47 & 85.23 & 66.96 \\
SCAP\(\dagger\) & 25.44 & 94.42 & 71.65 & 90.27 & 58.62 & 66.41 & 68.36 & 69.25 & 47.79 & 86.58 & 67.88 \\
BCA\(\dagger\) & 28.59 & 94.69 & 73.12 & 90.43 & 56.63 & 68.41 & 67.59 & 66.86 & 53.49 & 85.97 & 68.59 \\
PTA\(\dagger\) & 26.10 & 94.81 & 75.23 & 91.06 & \underline{61.57} & 69.21 & \underline{73.12} & 68.55 & 47.70 & 86.44 & 69.38 \\
\textbf{CSA (Ours)}\(\dagger\) & \textbf{31.13} & \textbf{95.13} & \textbf{78.57} & \textbf{92.42} & \textbf{63.77} & \textbf{70.36} & \textbf{73.36} & \textbf{70.53} & \underline{57.15} & \underline{87.60} & \textbf{72.00} \\
\midrule
\textbf{\textit{Improve over PTA}} & +5.03 & +0.32 & +3.34 & +1.36 & +2.20 & +1.15 & +0.24 & +1.98 & +9.45 & +1.16 & +2.62 \\
\bottomrule
\end{tabular}
}
\caption{\textbf{Full results on the cross-dataset benchmark with ViT-B/16 backbone.} Since CuPL does not report results on EuroSAT in the original paper, its EuroSAT result and 10-dataset average are denoted by ``--''. The last row reports the improvement of CSA over PTA. \(\dagger\) indicates training-free test-time adaptation methods.}
\label{tab:cross_dataset_vitb16}
\end{table*}

\begin{table}[t]
\centering
\small
\setlength{\tabcolsep}{2.5pt}
{
\begin{tabular}{lcccccc}
\toprule
Method & I.Net & -A & -V2 & -R & -S & OOD Avg. \\
\midrule
CLIP
& 66.73 & 47.87 & 60.86 & 73.98 & 46.09 & 57.20 \\
CuPL
& \textbf{75.54} & 50.23 & 63.00 & 78.16 & 49.60 & 60.25 \\
Tip-Adapter
& 70.75 & 51.04 & 63.41 & 77.76 & 48.88 & 60.27 \\
\midrule
TPT
& 68.98 & 54.77 & 63.45 & 77.06 & 47.94 & 60.81 \\
DPE
& \underline{71.91} & 59.63 & 65.44 & 80.40
& \underline{52.26} & 64.43 \\
Gs-Bias
& 70.57 & 56.61 & 64.62 & 80.49 & 50.33 & 63.01 \\
\midrule
TDA
& 69.51 & 60.11 & 64.67 & 80.24 & 50.54 & 63.89 \\
MTA
& 70.08 & 58.06 & 64.24 & 78.33 & 49.61 & 62.56 \\
BoostAdapter
& -- & \underline{64.53} & \underline{65.51}
& \underline{80.95} & 51.28 & \underline{65.57} \\
BCA
& 70.22 & 61.14 & 64.90 & 80.72 & 50.87 & 64.16 \\
PTA
& 70.28 & 61.15 & 64.85 & 80.79 & 51.00 & 64.45 \\
\textbf{CSA (Ours)}
& 70.31 & \textbf{64.88} & \textbf{65.73}
& \textbf{81.10} & \textbf{52.48} & \textbf{66.05} \\
\midrule
\textbf{\textit{Improve over PTA}}
& +0.03 & +3.73 & +0.88 & +0.31 & +1.48 & +1.60 \\
\bottomrule
\end{tabular}
}
\caption{\textbf{Performance comparison on the OOD benchmark with the ViT-B/16 backbone.}}
\label{tab:imagenet_ood_vitb16}
\end{table}

For classes with empty visual caches, we set \(l_{t,c}^{\mathrm{CSA}}=0\). We use the mean canonical correlation to estimate the reliability of the learned joint space and derive an adaptive gate:
\begin{equation}
\mathcal A_{\mathrm{VT}}^{(t)}=\frac{1}{r_t}\sum_{i=1}^{r_t}\rho_{t,i},\quad g_t=\operatorname{Sigmoid}\!\left(\gamma\left(\mathcal A_{\mathrm{VT}}^{(t)}-\delta\right)\right),
\label{eq:joint_gate}
\end{equation}
where \(\gamma\) controls the gate sharpness and \(\delta\) is the consistency threshold. A larger \(\mathcal A_{\mathrm{VT}}^{(t)}\) assigns more weight to the joint-space correction, whereas lower consistency preserves the cache-enhanced CLIP prediction. When fewer than two classes are represented in the cache, we set \(g_t=0\).

The final logit and prediction probability are:
\begin{equation}
l_{t,c}^{\mathrm{final}}=l_{t,c}^{\mathrm{base}}+g_tl_{t,c}^{\mathrm{CSA}},\qquad p_{t,c}^{\mathrm{final}}=\frac{\exp(l_{t,c}^{\mathrm{final}})}{\sum_{j=1}^{C}\exp(l_{t,j}^{\mathrm{final}})}.
\label{eq:joint_final_prediction}
\end{equation}

CSA periodically updates the class-matched statistics and joint-space
projections as the cache evolves, while all CLIP parameters remain frozen.
\section{Experiment}
\label{sec:experiment}
\subsection{Experimental Setup}
\label{sec:exxp_setup}

\textbf{Benchmarks.} Following prior studies~\cite{tpt,difftpt,tda}, we evaluate CSA under two widely adopted test-time adaptation settings: \textbf{out-of-distribution (OOD)} and \textbf{cross-dataset} benchmarks. The OOD benchmark consists of four ImageNet-derived datasets, including ImageNet-A~\cite{imageneta}, ImageNet-V2~\cite{imagenetv2}, ImageNet-R~\cite{imagenetr}, and ImageNet-Sketch~\cite{imagenetsk}. The cross-dataset benchmark covers ten diverse image classification datasets: FGVC-Aircraft~\cite{aircraft}, Caltech101~\cite{caltech101}, Stanford Cars~\cite{cars}, DTD~\cite{dtd}, Oxford Flowers102~\cite{flowers}, Food101~\cite{food101}, Oxford Pets~\cite{pets}, SUN397~\cite{sun397}, EuroSAT~\cite{eurosat}, and UCF101~\cite{ucf101}. Together, these benchmarks evaluate test-time adaptability across diverse domains and category distributions.

Following PTA~\cite{pta}, we further evaluate CSA on robust zero-shot point cloud classification using ModelNet-C~\cite{pmlr-v162-ren22c} and three ScanObjectNN-C~\cite{uy-scanobjectnn-iccv19} variants under seven common corruptions. \textbf{Detailed experimental settings and analyses are provided in the Appendix.}

\textbf{Comparison Methods.} 
We compare CSA with representative baselines from three classes:
zero-shot and prompt-learning methods, including CLIP~\cite{clip}, CuPL~\cite{cupl}, Tip-Adapter~\cite{tip}, CoOp~\cite{coop}, and CoCoOp~\cite{cocoop};
optimization-based TTA methods, including TPT~\cite{tpt}, DiffTPT~\cite{difftpt}, DPE~\cite{dpe}, HisTPT~\cite{histpt}, and Gs-Bias~\cite{gs-bias};
and training-free TTA methods, including TDA~\cite{tda}, MTA~\cite{mta}, BoostAdapter~\cite{BoostAdapter}, TPS~\cite{tps}, SCAP~\cite{scap}, BCA~\cite{bca}, and PTA~\cite{pta}. 
The last category avoids test-time optimization and mainly performs visual-side adaptation. Although BCA leverages semantic priors from CuPL-style descriptions, CSA further differs by explicitly modeling cross-modal alignment between visual and textual representations.

\textbf{Implementation Details.}
We use pre-trained CLIP with a Transformer-based text encoder~\cite{attention_is_all_you_need} and either ViT-B/16~\cite{vit} or ResNet-50~\cite{resnet} as the visual encoder. Following CuPL and BCA, we employ GPT-3~\cite{gpt3} \texttt{text-davinci-002} to generate eight descriptions per class. The class-wise cache follows TDA~\cite{tda} and BoostAdapter~\cite{BoostAdapter}, retaining high-confidence test samples according to predictive entropy. CSA updates its cross-modal projections every \(10\%\) of the test stream. All experiments use an NVIDIA RTX A6000 GPU with a batch size of 1, and results are averaged over three random seeds. \textbf{ResNet-50 results and further implementation details are provided in the Appendix.}

\subsection{Comparison with State-of-the-Art Methods}
\label{sec:main_result}
Following the evaluation protocols of TDA~\cite{tda}, we compare our method with several state-of-the-art approaches on both OOD and cross-dataset benchmarks. Note that HisTPT~\cite{histpt} does not report OOD results, CuPL~\cite{cupl} does not provide results on EuroSAT, and BoostAdapter~\cite{BoostAdapter} does not include ImageNet evaluation. 
\begin{table}[t]
\centering
\small
\setlength{\tabcolsep}{5pt}
{
\begin{tabular}{lccc}
\toprule
Method & Inference Speed & Memory & Cross-Dataset \\
       & (fps) & (GB) & Results \\
\midrule
CLIP & \textbf{82.3} & \textbf{0.7} & 64.59 \\
\midrule
TPT & 0.29 & 4.5 & 65.10 \\
DPE & 0.32 & 4.3 & 69.40 \\
\midrule
TDA~\(\dagger\) & 11.89 & 1.2 & 67.53 \\
BoostAdapter~\(\dagger\) & 11.23 & 1.2 & 68.68 \\
\textbf{CSA (Ours)}~\(\dagger\) & 30.12 & 1.2 & \textbf{72.00} \\
\bottomrule
\end{tabular}
}
\caption{\textbf{Comparison of inference speed, memory consumption, and cross-dataset results with ViT-B/16 backbone.} \(\dagger\) indicates training-free test-time adaptation methods.}
\label{tab:efficiency_comparison}
\end{table}

\begin{table}[t]
\centering
\small
\setlength{\tabcolsep}{12pt}
{
\begin{tabular}{lcc}
\toprule
Method & CD Avg. & OOD Avg. \\
\midrule
Baseline & 67.60 & 63.17 \\
\quad + CSA w/o CCA Align & 71.10 & 65.35 \\
\quad + CSA w/o CAJP & 71.03 & 65.50 \\
\quad + \textbf{CSA (Full)} & \textbf{72.00} & \textbf{66.05} \\
\bottomrule
\end{tabular}
}
\caption{\textbf{Ablation study of different alignment variants.}}
\label{tab:ablation_summary}
\end{table}

\textbf{Results on the Cross-Dataset Benchmark.} 
As shown in Table~\ref{tab:cross_dataset_vitb16}, CSA achieves strong
performance on the cross-dataset benchmark and {consistently outperforms existing training-free test-time adaptation methods}. 

With ViT-B/16 as the backbone, CSA obtains the best average accuracy of \textbf{\(72.00\%\)}, improving over PTA by \textbf{\(+2.62\%\)}. CSA achieves the best results on \textbf{8 out of 10} datasets and ranks second on the remaining two, demonstrating stable generalization under diverse distribution shifts. In particular, CSA improves over PTA by \textbf{\(+5.03\%\), \(+3.34\%\), \(+1.36\%\), and \(+9.45\%\)} on Aircraft, Flowers102, OxfordPets, and DTD, respectively, highlighting its advantages in fine-grained recognition and texture-sensitive scenarios. 

\begin{figure}[t]
    \centering
    \includegraphics[width=\linewidth]{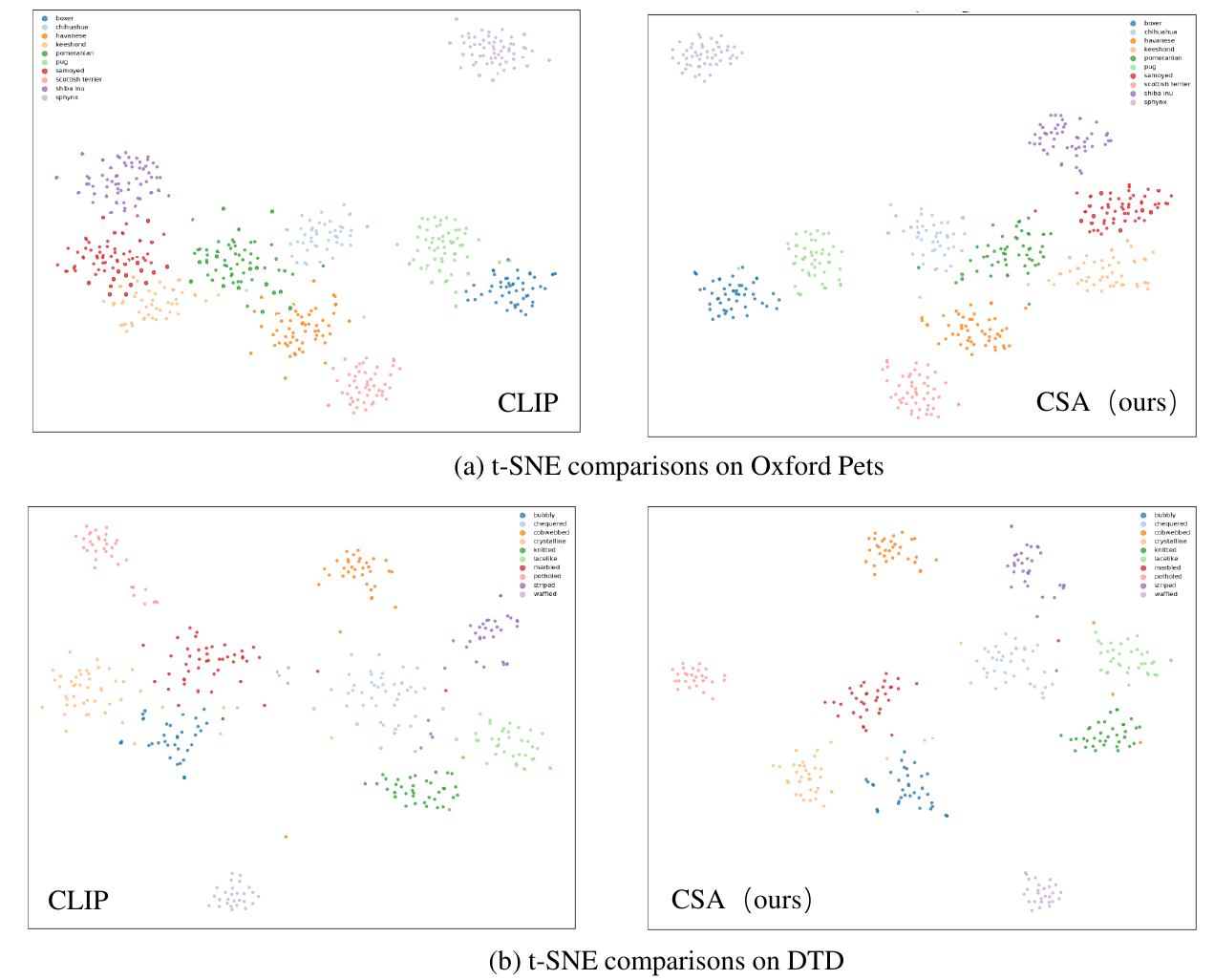}
    \caption{
\textbf{t-SNE visualization of CLIP and CSA features.}
We visualize the feature distributions on OxfordPets and DTD.
    }
    \label{fig:tsne}
\end{figure}
These results indicate that explicitly aligning visual and textual subspaces provides more reliable semantic guidance than visual-side adaptation alone. 

\textbf{Results on the OOD Benchmark.}
As shown in Table~\ref{tab:imagenet_ood_vitb16}, {CSA also achieves strong robustness on ImageNet and its OOD variants.} On the four OOD datasets, CSA obtains the best OOD average accuracy of \textbf{\(66.05\%\)}, improving over PTA by \textbf{\(+1.60\%\)} and over BoostAdapter by \textbf{\(+0.48\%\)}. CSA achieves the best performance on all four OOD variants, with gains of \textbf{\(+3.73\%\), \(+0.88\%\), \(+0.31\%\), and \(+1.48\%\)} over PTA on ImageNet-A, -V2, -R, and -S, respectively. 

These results demonstrate that CSA is robust to diverse distribution shifts, including adversarial, rendition, and sketch-style scenarios. While CuPL benefits from enriched textual descriptions on original ImageNet, its OOD generalization is limited. By explicitly aligning target-domain visual statistics with textual semantics,\textbf{ CSA achieves more robust adaptation under shifted distributions.}

\textbf{Efficiency Analysis.}
As shown in Table~\ref{tab:efficiency_comparison}, the proposed CSA requires only \(1.2\) GB of memory and achieves an inference speed of \(30.12\) fps, corresponding to \(33.2\) ms per image. Compared with the strongest training-free baseline BoostAdapter, CSA is about \(2.7\times\) faster while improving the Cross-Dataset accuracy by \(+3.32\%\). Moreover, CSA substantially outperforms optimization-based methods such as TPT and DPE in efficiency, achieving over \(90\times\) faster inference while also delivering superior accuracy. These results demonstrate that CSA achieves a favorable balance between generalization performance and test-time efficiency.

\subsection{Ablation Study}
\label{sec:aliation}

\textbf{Effectiveness of CSA.}
We conduct ablation studies to evaluate the contribution of CCA-based alignment and consistency-aware joint prediction. All variants use the same augmented textual prototypes, ensuring that the improvements come from the proposed adaptation mechanism. 

As shown in Table~\ref{tab:ablation_summary}, removing CCA alignment reduces the CD and OOD averages from \(72.00\%\) to \(71.10\%\) and from \(66.05\%\) to \(65.35\%\), respectively, demonstrating the importance of learning a shared visual--text joint space. Removing CAJP further decreases the performance to \(71.03\%\) and \(65.50\%\), indicating that consistency-aware fusion provides additional robustness. Combining both components achieves the best results, with \(72.00\%\) CD and \(66.05\%\) OOD accuracy, validating their complementary effects.
 \textbf{Detailed per-dataset results are provided in the Appendix.}

\begin{figure}[t]
    \centering
    \includegraphics[width=0.9\linewidth]{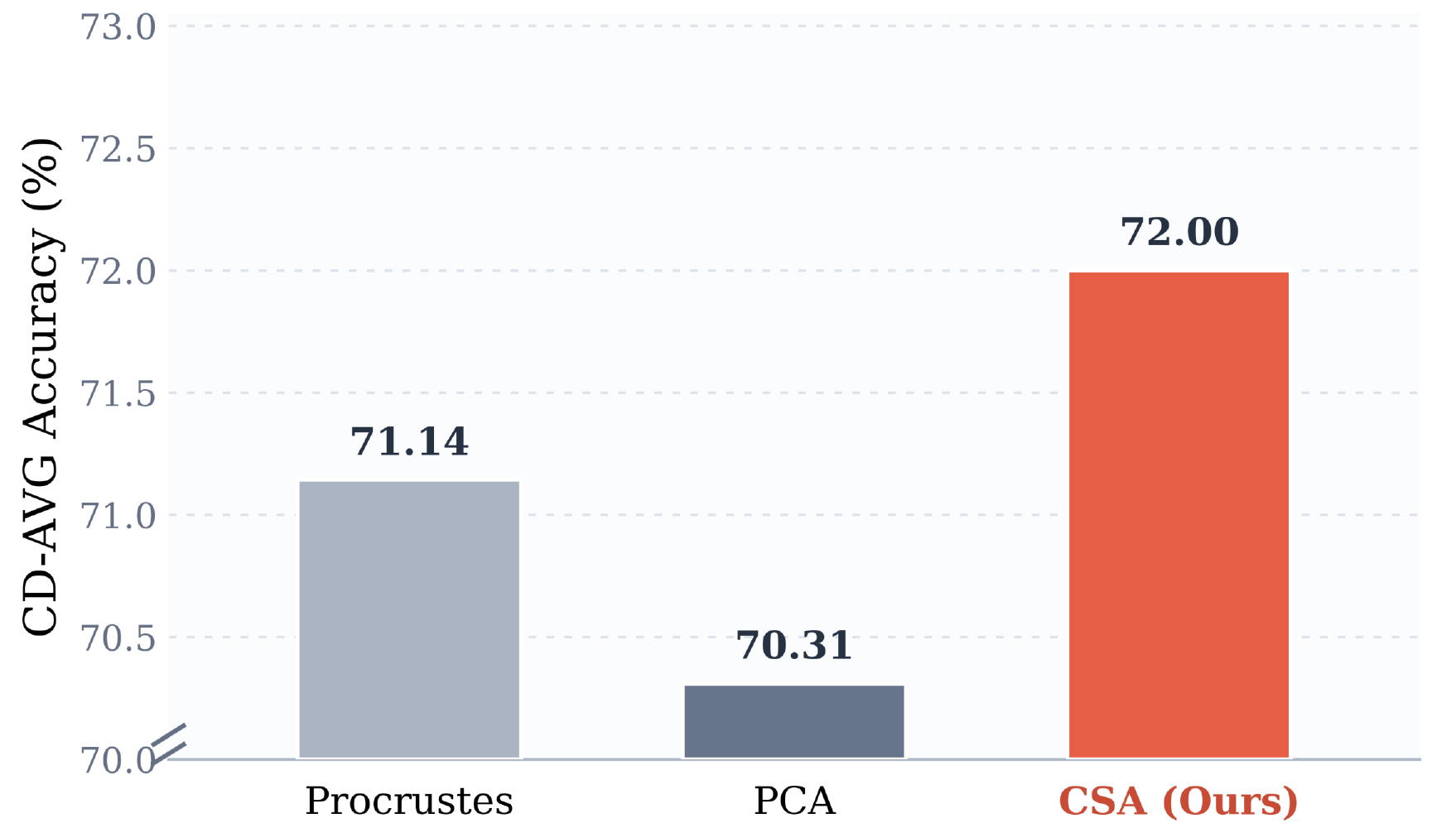}
\caption{\textbf{Comparison with alternative space transformation strategies on the cross-dataset benchmark.}}
    \label{fig:other_transform}
\end{figure}

\begin{figure}[t]
    \centering
    \includegraphics[width=\linewidth]{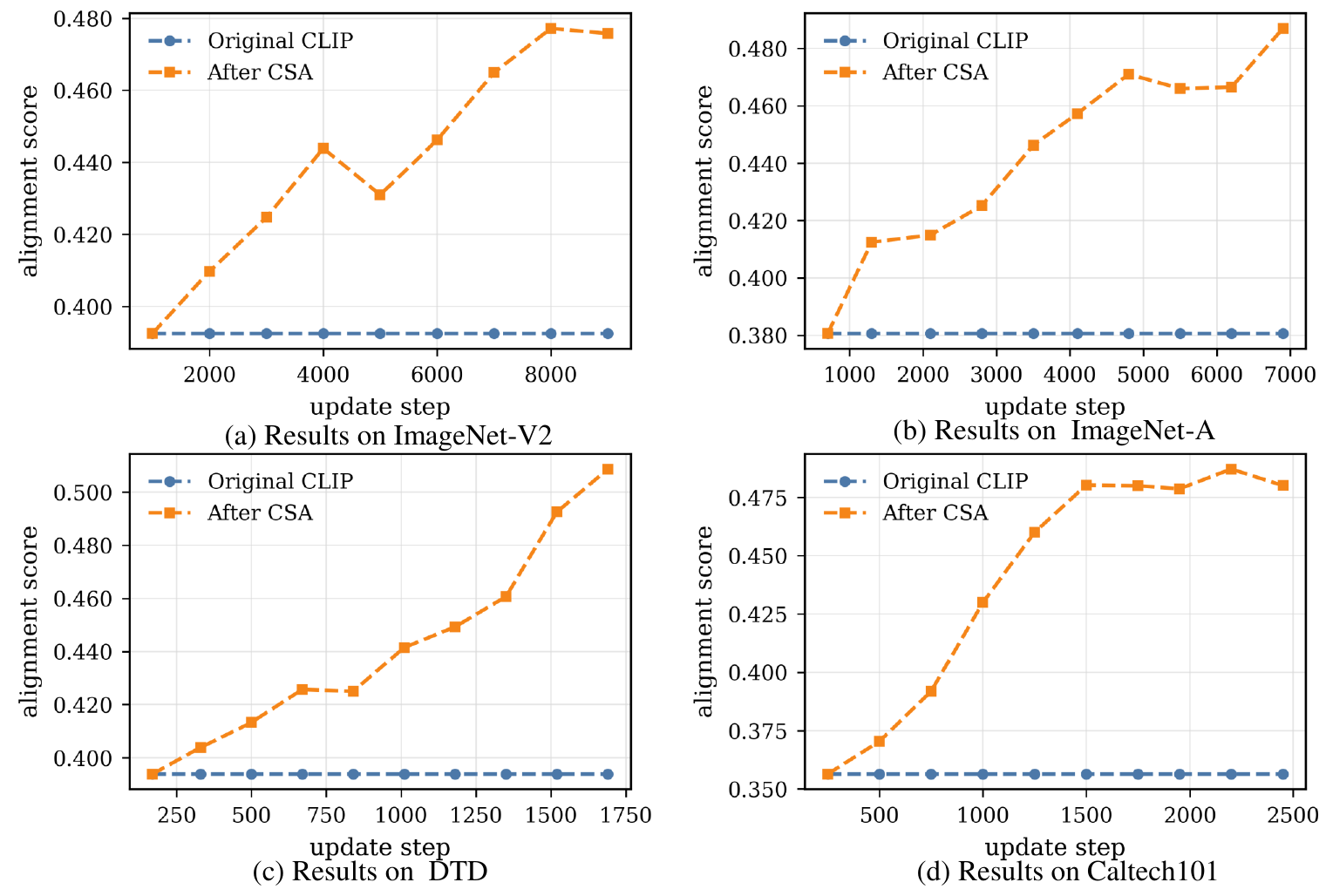}
\caption{
\textbf{Evolution of vision--text subspace consistency during test-time.}}

    \label{fig:alignment_evolution}
\end{figure}

\textbf{Comparison with Alternative Transformations.}
As shown in Fig.~\ref{fig:other_transform}, CSA achieves a CD average accuracy of \(72.00\%\), outperforming Procrustes and PCA by \(0.86\) and \(1.69\) percentage points, respectively. PCA retains directions with large intra-modal variance but does not exploit the correspondence between visual and textual prototypes, while Procrustes estimates a global orthogonal mapping without explicitly identifying their correlated semantic factors. In contrast, CSA leverages class-matched prototype pairs to extract the most correlated directions across the two modalities, yielding a shared space that better preserves their class-level correspondence. These results demonstrate the effectiveness of explicitly modeling cross-modal correlations for training-free test-time adaptation.

\textbf{Visualization Analysis.}
To further analyze CSA, we visualize the feature distributions of CLIP and CSA using t-SNE in Fig.~\ref{fig:tsne}. On both OxfordPets and DTD, CLIP features show scattered clusters with category overlap, while CSA produces more compact and separable class distributions. The improvement is particularly notable on DTD, where texture classes are highly ambiguous under distribution shifts. These results indicate that \textbf{CSA enhances visual discriminative structures through cross-modal semantic guidance}, improving intra-class compactness and inter-class separability.

As shown in Fig.~\ref{fig:alignment_evolution}, we track the
vision--text subspace consistency defined
in Eq.~\eqref{eq:motivating_score}. Compared with the initial
frozen CLIP reference, CSA consistently improves the subspace
consistency as online updates proceed. Despite minor fluctuations, \textbf{the overall upward trends indicate that accumulated target-domain statistics enable more reliable cross-modal structural alignment.}
\begin{figure}[t]
    \centering
    \includegraphics[width=\linewidth]{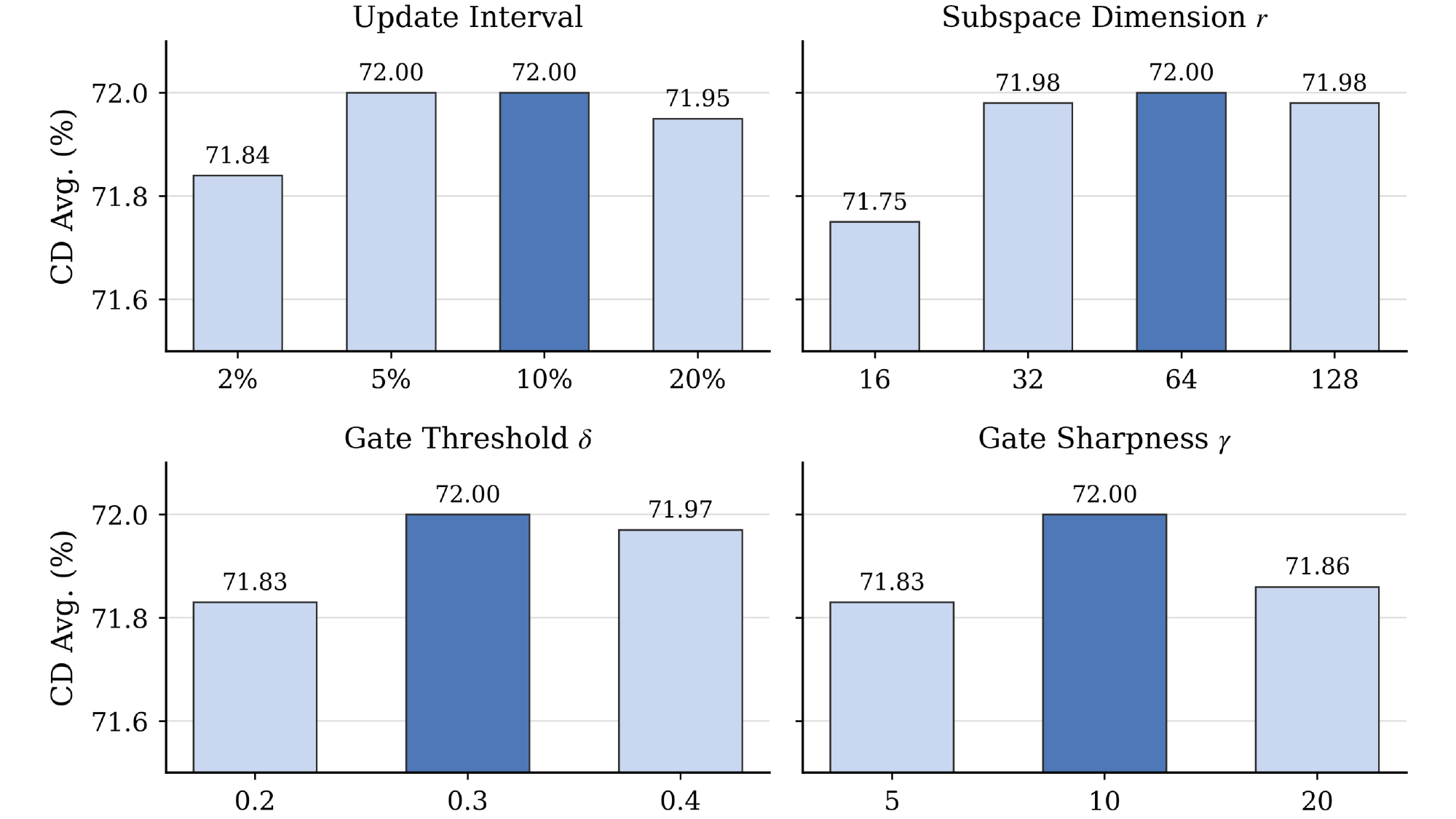}
\caption{\textbf{Hyperparameter sensitivity of CSA on the cross-dataset benchmark.} 
We report CD Avg. under different update intervals, subspace dimensions \(r\), gate thresholds \(\delta\), and gate sharpness values \(\gamma\).}
    \label{fig:hyperparameter_sensitivity}
\end{figure}
\subsection{Hyperparameter Sensitivity Analysis.}
We further analyze the sensitivity of CSA to several key hyperparameters in Fig.~\ref{fig:hyperparameter_sensitivity}. 

\textbf{Update Interval.} As shown in Fig.~\ref{fig:hyperparameter_sensitivity}(a), CSA remains stable
when recomputing the cross-modal subspaces at different intervals. Updating too frequently brings limited additional gains, while an overly sparse update may slightly reduce performance due to delayed adaptation to the target-domain statistics. We therefore update the CSA transformation every \(10\%\) of the
test stream by default.

\textbf{Subspace Dimension \(r\).}
Figure~\ref{fig:hyperparameter_sensitivity}(b) shows the influence of the number of retained semantic directions. A small \(r\) may discard useful shared semantic information, whereas an excessively large \(r\) may introduce noisy directions. CSA achieves the best performance at \(r=64\), and remains
consistently stable across a wide range of values.

\textbf{Gate Threshold \(\delta\).}
Figure~\ref{fig:hyperparameter_sensitivity}(c) reports the effect of the consistency threshold. The best accuracy is obtained at \(\delta=0.3\), indicating that a moderate threshold is sufficient to determine when cross-modal alignment should be trusted.

\textbf{Gate Sharpness \(\gamma\).}
As shown in Fig.~\ref{fig:hyperparameter_sensitivity}(d), CSA is also robust to the sharpness of the adaptive gate. A moderate value \(\gamma=10\) achieves the best result, while too small or too large values slightly weaken the adaptivity of the gate.

\textbf{Detailed per-dataset results for all hyperparameter settings,
together with the sensitivity analysis of \(\alpha_{\mathrm{CSA}}\), are provided in the Appendix.}

\section{Conclusion}
We presented CSA, a training-free framework that learns a target-aware visual--textual correlation space via regularized CCA. CSA projects class-matched representations into shared canonical coordinates and uses their correlations to estimate reliability. A consistency-aware gate then integrates correlation-space predictions with cache-enhanced CLIP outputs while preserving the base prediction as a residual. Experiments show consistent accuracy and efficiency improvements across cross-dataset and OOD benchmarks without backpropagation or parameter updates.

\textbf{Limitation and Future Work.}
CSA has currently been evaluated only on discriminative vision-language models. Future work will extend it to LVLMs and broader multimodal tasks.

\section*{Acknowledgments}
This work was supported by the Generation Artificial Intelligence–National Science and Technology Major Project under Grant No. 2026ZD0125000, the JST SPRING, Japan, under Grant No. JPMJSP2108, the National Natural Science Foundation of China under Grant No. 62606333, the Guangdong Provincial Key Laboratory of Computility Microelectronics under Grant No. 2024B1212010007, and the Guangdong Provincial Key Areas Project of Regular Higher Educational Institutions under Grant No. 2025ZDZX3029.

\bibliography{aaai2027}
\clearpage
\appendix
\section{Additional Experimental Details}
Following the positive-cache configuration of TDA~\cite{tda} and the fixed-capacity design of BoostAdapter~\cite{BoostAdapter}, we set the capacity of the visual cache for each class to K=3. Specifically, for each pseudo-class, the cache retains at most three high-confidence visual features. Once the cache exceeds its capacity, the entry with the highest predictive entropy is discarded. Detailed information about the datasets is provided in Table~\ref{tab:supp_datasets}.

\begin{table*}[t]
  \centering
  \small
  \setlength{\tabcolsep}{2pt}
  \resizebox{\textwidth}{!}{%
  \begin{tabular}{lccccccccccc}
    \toprule
    Method & Aircraft & Caltech101 & Flowers102 & Oxford Pets & EuroSAT & SUN397 & UCF101 & Stanford Cars & DTD & Food101 & Average \\
    \midrule
    CLIP                  & 16.11 & 87.26 & 62.77 & 82.97 & 25.79 & 60.85 & 59.48 & 55.89 & 40.37 & 74.82 & 56.63 \\
    CoOp                  & 15.12 & 86.53 & 61.55 & 87.00 & 26.20 & 58.15 & 59.05 & 55.32 & 37.29 & 75.59 & 56.18 \\
    CoCoOp                & 14.61 & 86.38 & 65.57 & \underline{88.39} & 28.73 & 59.61 & 57.10 & 56.22 & 38.53 & 76.20 & 57.13 \\
    \midrule
    TPT                   & 17.58 & 87.02 & 62.69 & 84.49 & 28.33 & 61.46 & 60.82 & 58.46 & 40.84 & 74.88 & 57.66 \\
    DiffTPT               & 17.60 & 86.89 & 63.53 & 83.40 & 41.04 & 62.72 & 62.97 & \underline{60.71} & 40.72 & \textbf{79.21} & 59.88 \\
    DPE                   & 19.80 & \textbf{90.83} & 67.60 & 85.97 & 41.67 & \underline{64.24} & 61.98 & 59.26 & \underline{50.18} & 77.83 & 61.94 \\
    \midrule
    CuPL$^{\dagger}$      & 19.59 & 89.29 & 65.44 & 84.84 & -- & 62.55 & 58.97 & 57.28 & 48.64 & 76.94 & -- \\
    BCA$^{\dagger}$       & \underline{19.89} & 89.70 & 66.30 & 85.58 & 42.12 & 63.38 & 63.51 & 58.13 & 48.58 & 77.19 & 61.44 \\
    TDA$^{\dagger}$       & 17.61 & 89.70 & \underline{68.74} & 86.18 & 42.11 & 62.53 & 64.18 & 57.78 & 43.74 & 77.75 & 61.03 \\
    PTA$^{\dagger}$       & 17.44 & 88.64 & 68.49 & 86.67 & \underline{51.63} & 62.86 & \underline{66.43} & 59.35 & 44.98 & 76.83 & \underline{62.33} \\
    \textbf{CSA (Ours)}$^{\dagger}$ & \textbf{21.70} & \underline{90.01} & \textbf{71.70} & \textbf{88.68} & \textbf{53.27} & \textbf{65.09} & \textbf{66.84} & \textbf{60.73} & \textbf{52.62} &  \underline{78.02} & \textbf{64.87} \\
    \midrule
    \textit{Improve over PTA} & \textit{+4.26} & \textit{+1.37} & \textit{+3.21} & \textit{+2.01} & \textit{+1.64} & \textit{+2.23} & \textit{+0.41} & \textit{+1.38} & \textit{+7.64} & \textit{+1.19} & \textit{+2.54} \\
    \bottomrule
  \end{tabular}%
  }
  \caption{Full results on the cross-dataset benchmark with a ResNet-50 backbone. $\dagger$ denotes a training-free test-time adaptation method. Bold and underlined values indicate the best and second-best results, respectively.}
  \label{tab:resnet50_cross_dataset}
\end{table*}

\begin{table*}[t]
  \centering
  \small
  \setlength{\tabcolsep}{9pt}
  {%
  \begin{tabular}{lccccccc}
    \toprule
    Method & ImageNet & ImageNet-A & ImageNet-V2 & ImageNet-R & ImageNet-S & Average & OOD Average \\
    \midrule
    CLIP                  & 59.81 & 23.24 & 52.91 & 60.72 & 35.48 & 46.43 & 43.09 \\
    CoOp                  & \underline{63.33} & 23.06 & 55.40 & 56.60 & 34.67 & 46.61 & 42.43 \\
    CoCoOp                & 62.81 & 23.32 & 55.72 & 57.74 & 34.48 & 46.81 & 42.82 \\
    Tip-Adapter           & 62.03 & 23.13 & 53.97 & 60.35 & 35.74 & 47.04 & 43.30 \\
    \midrule
    TPT (NeurIPS-22)      & 60.74 & 26.67 & 54.70 & 59.11 & 35.09 & 47.26 & 43.89 \\
    DiffTPT (ICCV-23)     & 60.80 & \underline{31.06} & 55.80 & 58.80 & 37.10 & 48.71 & 45.69 \\
    DPE (NeurIPS-24)      & \textbf{63.41} & 30.15 & \underline{56.72} & \underline{63.72} & \textbf{40.03} & \underline{50.81} & \underline{47.66} \\
    \midrule
    TDA (CVPR-24)$^{\dagger}$ & 61.35 & 30.29 & 55.54 & 62.58 & 38.12 & 49.58 & 46.63 \\
    BCA (CVPR-25)$^{\dagger}$ & 61.81 & 30.55 & 56.58 & 62.89 & 38.08 & 49.94 & 46.98 \\
    \textbf{CSA (Ours)}$^{\dagger}$ & 63.30 & \textbf{35.39} & \textbf{57.64} & \textbf{63.90} & \underline{39.85} & \textbf{52.02} & \textbf{49.20} \\
    \bottomrule
  \end{tabular}%
  }
  \caption{Full results on the OOD/domain-shift benchmark with a ResNet-50 backbone. $\dagger$ denotes a training-free method. Average is computed over ImageNet and the four shifted domains, whereas OOD Average is computed only over ImageNet-A, ImageNet-V2, ImageNet-R, and ImageNet-S. }
  \label{tab:resnet50_domain_benchmark}
\end{table*}


\begin{table*}[t]
    \centering
    \small
    \setlength{\tabcolsep}{5.0pt}

    \begin{tabular}{
        >{\centering\arraybackslash}p{4.0cm}
        l
        *{8}{c}
    }
        \toprule
        \textbf{Dataset} &
        \textbf{Method} &
        \textbf{\shortstack{Add\\Global}} &
        \textbf{Add Local} &
        \textbf{Drop Global} &
        \textbf{Drop Local} &
        \textbf{Rotate} &
        \textbf{Scale} &
        \textbf{Jitter} &
        \textbf{Average} \\
        \midrule

        \multirow{4}{*}{\textbf{ModelNet-C}}
        & ULIP
        & 33.55 & 43.92 & 54.70 & 50.89
        & 55.27 & 50.20 & 44.08 & 47.52 \\

        & Point-Cache
        & 46.15 & 47.85 & 59.16 & 56.00
        & \underline{61.47} & 55.35 & 48.91 & 53.56 \\

        & PTA
        & \underline{48.78} & \underline{51.17}
        & \underline{61.54} & \underline{56.69}
        & 61.42 & \underline{56.44}
        & \underline{49.88} & \underline{55.13} \\

        & CSA(ours)
        & \textbf{50.19} & \textbf{53.70}
        & \textbf{64.38} & \textbf{58.07}
        & \textbf{61.91} & \textbf{57.00}
        & \textbf{51.25} & \textbf{56.64} \\
        \midrule

        \multirow{4}{*}{\textbf{ScanObjectNN (OBJ-ONLY)}}
        & ULIP
        & 31.50 & 34.77 & 51.29 & 38.38
        & 48.36 & 44.58 & 36.83 & 40.82 \\

        & Point-Cache
        & 32.01 & 38.04 & \underline{54.56} & 45.27
        & 50.95 & 45.96 & 39.24 & 43.72 \\

        & PTA
        & \underline{34.76} & \underline{39.76}
        & 53.53 & \underline{45.78}
        & \underline{51.81} & \underline{46.47}
        & \underline{39.59} & \underline{44.53} \\

        & CSA(ours)
        & \textbf{35.76} & \textbf{41.73}
        & \textbf{56.00} & \textbf{46.89}
        & \textbf{53.22} & \textbf{46.93}
        & \textbf{40.68} & \textbf{45.89} \\
        \midrule

        \multirow{4}{*}{\textbf{ScanObjectNN (OBJ-BG)}}
        & ULIP
        & 27.19 & 25.82 & 45.61 & 34.25
        & 40.96 & 40.10 & 30.98 & 34.99 \\

        & Point-Cache
        & 28.23 & 30.12 & 48.71 & 40.45
        & 43.55 & 40.28 & \underline{34.42} & 37.97 \\

        & PTA
        & \underline{32.36} & \underline{30.98}
        & \underline{52.15} & \underline{42.00}
        & \underline{48.53} & \underline{46.64}
        & 32.19 & \underline{40.69} \\

        & CSA(ours)
        & \textbf{33.30} & \textbf{32.51}
        & \textbf{54.56} & \textbf{43.62}
        & \textbf{48.92} & \textbf{49.1}
        & \textbf{35.07} & \textbf{42.44} \\
        \midrule

        \multirow{4}{*}{\textbf{ScanObjectNN (hardest)}}
        & ULIP
        & 19.26 & 18.39 & 30.99 & 23.91
        & 27.48 & 26.34 & 21.44 & 23.97 \\

        & Point-Cache
        & 23.46 & \underline{22.69} & 34.70 & 31.75
        & 33.00 & 28.28 & \textbf{25.05} & 28.42 \\

        & PTA
        & \underline{24.18} & 22.07
        & \underline{38.41} & \underline{32.51}
        & \underline{34.21} & \underline{30.78}
        & 23.63 & \underline{29.40} \\

        & CSA(ours)
        & \textbf{24.88} & \textbf{23.16}
        & \textbf{40.18} & \textbf{33.30}
        & \textbf{34.48} & \textbf{31.09}
        & \underline{24.28} & \textbf{30.20} \\
        \bottomrule
    \end{tabular}

    \caption{
    Comparison of recognition accuracy on ModelNet-C
    and three corrupted variants of ScanObjectNN-C,
    each including seven types of corruptions.
    Results are reported at corruption severity level 2.
    Each clean point cloud contains 1,024 points.
    The last column reports the average across the seven corruption types.
    }
    \label{tab:pointcloud_results}
\end{table*}

Following the LLM-based textual enrichment protocols of CuPL
\cite{cupl} and BCA \cite{bca}, we
generate $L=8$ additional class-specific descriptions for each
category. These descriptions are encoded once by the frozen CLIP
text encoder, after which their embeddings are averaged and
$\ell_2$-normalized to construct the textual prototype
$\tau_c$. The original hand-crafted CLIP prompt is retained for
the zero-shot anchor prediction. The prompt templates used to
generate the additional descriptions are provided in
Table~\ref{tab:prompt_templates}. All generated descriptions are
fixed across runs and introduce no additional test-time cost.

For regularized CCA, we add an isotropic ridge term
$\lambda I$ to both within-modality covariance matrices, following
the regularized covariance formulation commonly used in CCA
\cite{andrew2013deep}. We set $\lambda=10^{-4}$, consistent with
the numerical regularization adopted by the reference DCCA
implementation in \texttt{mvlearn} \cite{perry2021mvlearn}.
The same values of $K$, $L$, and $\lambda$ are used for all
datasets and backbones without per-dataset tuning or access to
target labels.

\begin{table}[t]
    \centering
    \small

    \setlength{\tabcolsep}{15pt}
    {
    \begin{tabular}{l| c c}
    \toprule
    Dataset & Classes & Test Samples\\
    \midrule
    \multicolumn{3}{c}{(a) {OOD benchmark}}\\
    \midrule
    ImageNet & 1,000 & 50,000 \\
    ImageNet-V2 & 1,000  & 10,000\\
    ImageNet-S  & 1,000 & 
    50,000\\
    ImageNet-A & 200  & 7,500 \\
    ImageNet-R & 200 & 30,000 \\
    \midrule
    \multicolumn{3}{c}{(b) {Cross-Dataset benchmark}}\\
    \midrule
    Aircraft & 100 & 3,333 \\
    Caltech101 & 101 & 2,465 \\
    Cars & 196 & 8,041 \\
    DTD & 47 & 1,692 \\
    EuroSAT & 10 & 8,100 \\
    Flowers102 & 102 & 2,463 \\
    Food101 & 101 & 30,300 \\
    Pets & 37 & 3,669 \\
    SUN397 & 397 & 19,850 \\
    UCF101 & 101 & 3,783 \\
    \bottomrule
    \end{tabular}
    }
        \caption{\textbf{Datasets Information.} Overview of datasets in the OOD benchmark and Cross-Dataset benchmark, including the number of classes and test samples for each dataset.}
    \label{tab:supp_datasets}
    \vspace{-0.2in}
\end{table}

\section{Additional Experiment Results}

\paragraph{Cross-Dataset Results with ResNet-50.}
As shown in Table~\ref{tab:resnet50_cross_dataset}, CSA achieves an average accuracy of $64.87\%$ with the ResNet-50 backbone,
outperforming the strongest training-free baseline PTA by
$2.54$ percentage points and the strongest optimization-based
baseline DPE by $2.93$ points. CSA obtains the best results on
eight out of the ten datasets and ranks second on Caltech101
and Food101. Compared with PTA, particularly notable gains are
observed on DTD ($+7.64$), Aircraft ($+4.26$), Flowers102
($+3.21$), and SUN397 ($+2.23$). The improvements on both
fine-grained recognition datasets and the texture-oriented DTD
dataset suggest that the learned correlation space can effectively
exploit complementary visual and textual structures under diverse
domain shifts. Together with the ViT-B/16 results in the main
paper, these results demonstrate that CSA generalizes across both
convolutional and Transformer-based visual encoders.

\paragraph{OOD Results with ResNet-50.}
Table~\ref{tab:resnet50_domain_benchmark} reports the results on ImageNet
and its four OOD variants using the ResNet-50 backbone. CSA
achieves an overall average of $52.02\%$ and an OOD average of
$49.20\%$, outperforming DPE by $1.21$ and $1.54$ percentage
points, respectively. It achieves the best performance on
ImageNet-A, ImageNet-V2, and ImageNet-R, while ranking second
on the original ImageNet and ImageNet-Sketch datasets. In
particular, CSA improves ImageNet-A accuracy from $30.15\%$
with DPE to $35.39\%$, corresponding to a substantial gain of
$5.24$ points. CSA also exceeds BCA by $2.22$ points in OOD
average accuracy. These results confirm that the advantage of
explicit cross-modal alignment remains consistent when replacing
the ViT backbone with a convolutional visual encoder.

\paragraph{Results on Robust Point-Cloud Recognition.}
As shown in Table~\ref{tab:pointcloud_results}, CSA consistently
improves robust zero-shot point-cloud recognition across
ModelNet-C and all three corrupted ScanObjectNN variants. In
terms of the average accuracy over the seven corruption types,
CSA outperforms PTA by $1.51$, $1.36$, $1.75$, and $0.80$
percentage points on ModelNet-C, ScanObjectNN (OBJ-ONLY),
ScanObjectNN (OBJ-BG), and ScanObjectNN (hardest),
respectively. CSA achieves the best result in $27$ out of the
$28$ dataset-corruption combinations and obtains the highest
average accuracy on all four benchmarks. The only exception is
Jitter on the hardest ScanObjectNN split, where Point-Cache
achieves $25.05\%$ compared with $24.28\%$ for CSA.
Nevertheless, CSA still obtains the best overall accuracy of
$30.20\%$ on this split. These results demonstrate that the
proposed class-level cross-modal transformation is not restricted
to image-based CLIP representations and can also generalize to
vision-language representations of 3D point clouds.

\section{Additional Ablation Study}
\paragraph{Detailed Cross-Dataset Ablation.}
Table~\ref{tab:detailed_cd_ablation} presents the per-dataset
contributions of the proposed components. The complete CSA
framework improves the cross-dataset average from $67.60\%$
for the cache-enhanced baseline to $72.00\%$, yielding an
absolute gain of $4.40$ percentage points. Removing CCA-based
alignment decreases the average accuracy to $71.10\%$, whereas
removing consistency-aware joint prediction (CAJP) reduces it
to $71.03\%$. Thus, CCA alignment and CAJP contribute $0.90$
and $0.97$ percentage points over their corresponding ablated
variants, respectively.

Importantly, the complete method consistently outperforms all
ablated variants on every dataset. Relative to the baseline,
the largest improvements are observed on EuroSAT ($+8.71$),
Flowers102 ($+7.14$), UCF101 ($+6.69$), and DTD ($+5.30$).
CCA-based alignment is particularly beneficial on EuroSAT,
DTD, and Flowers102, where it improves the corresponding
non-CCA variant by $2.42$, $1.65$, and $1.22$ points.
Meanwhile, CAJP provides pronounced improvements on EuroSAT
and SUN397. These results show that CCA-based structural
alignment and reliability-aware prediction integration provide
complementary benefits across different types of distribution
shifts.

\paragraph{Detailed OOD Ablation.}
The detailed OOD results in Table~\ref{tab:detailed_ood_ablation}
further validate the complementary effects of the two main
components. Full CSA achieves an OOD average of $66.05\%$,
improving the cache-enhanced baseline by $2.88$ percentage
points. Removing CCA alignment decreases the OOD average to
$65.35\%$, while removing CAJP results in an average of
$65.50\%$.

The contribution of CCA alignment is especially evident on
ImageNet-A and ImageNet-Sketch, where the complete method
outperforms the non-CCA variant by $0.85$ and $1.30$ points,
respectively. Similarly, CAJP improves the corresponding
ungated variant by $0.92$ points on ImageNet-A and $0.78$
points on ImageNet-Sketch. These improvements indicate that
learning a correlated visual-textual space is particularly useful
under substantial distribution shifts, while the adaptive gate
prevents unreliable joint-space corrections from overwhelming
the cache-enhanced CLIP prediction.

\paragraph{Plug-and-Play Compatibility.}
We further investigate whether CSA can serve as a generic
cross-modal correction module for existing training-free
test-time adaptation methods. Specifically, we integrate CSA
with TDA, BCA, and PTA without modifying their original
cache construction, prototype update, or prediction rules.
The output of each base adapter is retained as the anchor
prediction, while the CCA-space correction is incorporated
through the proposed reliability-aware gate.

As shown in Table~\ref{tab:plug_and_play}, CSA consistently
improves all three base adapters. On the cross-dataset
benchmark, the improvements range from 2.32 to 2.83
percentage points, with an average gain of 2.49 points.
On the OOD benchmark, CSA provides consistent gains from
1.19 to 1.73 points, averaging 1.41 points. In particular,
integrating CSA with PTA achieves the best results of
72.21\% CD Avg. and 66.18\% OOD Avg.

These improvements are obtained using an identical CSA
configuration for all base adapters, without method-specific
hyperparameter tuning. The results demonstrate that the
benefits of cross-modal correlation modeling are
complementary to different visual-side adaptation
strategies and are not tied to a particular cache or
prototype construction mechanism.

\paragraph{Effect of LLM-generated Descriptions.}
Table~\ref{tab:text_prompt_fairness} separates the contribution
of additional textual knowledge from that of the proposed
cross-modal adaptation mechanism. Directly replacing the
hand-crafted classifier with GPT-3 descriptions only provides
limited improvements of $0.74$ and $0.55$ percentage points on
the CD and OOD benchmarks, respectively. In contrast, CSA using
only the standard class-name prototypes already achieves
$71.12\%$ CD Avg. and $65.42\%$ OOD Avg., substantially
outperforming the cache-enhanced baseline without relying on
external descriptions. Incorporating the additional descriptions
further improves the results to $72.00\%$ and $66.05\%$.
These results indicate that enriched textual descriptions are
complementary to, rather than solely responsible for, the gains
of CSA.

\paragraph{Robustness to Description Generators.}
We further replace GPT-3 with DeepSeek-V3 and Qwen3 while
keeping the prompt templates, the number of descriptions, and
all CSA hyperparameters unchanged. As shown in
Table~\ref{tab:llm_description_stability}, CSA exhibits only
minor variations across the three description generators. The
maximum performance gaps are $0.12$ percentage points on the
cross-dataset benchmark and $0.14$ points on the OOD benchmark.
This demonstrates that CSA does not rely on descriptions produced
by a specific LLM and remains stable under different sources of
textual semantic knowledge.

\paragraph{Sensitivity to the CSA Coefficient.}
Table~\ref{tab:alpha_csa_sensitivity} analyzes the influence of
the correction coefficient $\alpha_{\mathrm{CSA}}$. When
$\alpha_{\mathrm{CSA}}$ is extremely small, the contribution of
the correlation-space prediction is insufficient, resulting in an
average accuracy of only $68.95\%$ at
$\alpha_{\mathrm{CSA}}=0.001$. Performance gradually improves
as the coefficient increases and reaches the highest average
accuracy of $72.00\%$ at $\alpha_{\mathrm{CSA}}=20$.

CSA remains particularly stable over the broad range
$\alpha_{\mathrm{CSA}}\in[10,25]$, where the average accuracy
varies only between $71.81\%$ and $72.00\%$. Increasing the
coefficient beyond $20$ provides no further improvement and
slightly reduces the average accuracy, suggesting that an
excessively strong correction may weaken the anchoring effect of
the base CLIP prediction. We therefore use
$\alpha_{\mathrm{CSA}}=20$ as the fixed default for all datasets.

\begin{table*}[t]
\centering
\small
\setlength{\tabcolsep}{2pt}
{
\begin{tabular}{lccccccccccc}
\toprule
Method & Aircraft & Caltech101 & Flowers102 & OxfordPets & EuroSAT & SUN397 & UCF101 & Stanford Cars & DTD & Food101 & Average \\
\midrule
Baseline & 27.41 & 93.88 & 71.43 & 89.21 & 55.06 & 67.27 & 66.67 & 68.83 & 51.85 & 84.35 & 67.60 \\
\quad +CSA w/o CCA  & 30.00 & 94.81 & 77.35 & 91.79 & 61.35 & 70.00 & 73.09 & 69.90 & 55.50 & 87.20 & 71.10 \\
\quad +CSA w/o CAJP  & 30.18 & 94.93 & 77.63 & 91.52 & 60.49 & 69.17 & 73.06 & 69.89 & 56.21 & 87.22 & 71.03 \\
\quad +\textbf{CSA (Full)} & \textbf{31.13} & \textbf{95.13} & \textbf{78.57} & \textbf{92.42} & \textbf{63.77} & \textbf{70.36} & \textbf{73.36} & \textbf{70.53} & \textbf{57.15} & \textbf{87.60} & \textbf{72.00} \\
\bottomrule
\end{tabular}
}
\caption{\textbf{Detailed ablation results on the cross-dataset benchmark.} The results are reported with the ViT-B/16 backbone.}
\label{tab:detailed_cd_ablation}
\end{table*}
\begin{table*}[t]
\centering
\small
\setlength{\tabcolsep}{24pt}
{
\begin{tabular}{lccccc}
\toprule
Method & -A & -V2 & -R & -S & OOD Avg. \\
\midrule
Baseline & 59.37 & 63.90 & 79.78 & 49.62 & 63.17 \\
\quad + CSA w/o CCA Align  & 64.03 & 65.40 & 80.77 & 51.18 & 65.35 \\
\quad + CSA w/o CAJP  & 63.96 & 65.29 & 81.05 & 51.70 & 65.50 \\
\quad + \textbf{CSA (Full)} & \textbf{64.88} & \textbf{65.73} & \textbf{81.10} & \textbf{52.48} & \textbf{66.05} \\
\bottomrule
\end{tabular}
}
\caption{\textbf{Detailed ablation results on ImageNet OOD variants.} OOD Avg. is computed over ImageNet-A, ImageNet-V2, ImageNet-R, and ImageNet-S.}
\label{tab:detailed_ood_ablation}
\end{table*}
\begin{table}[t]
    \centering
    \small
    \setlength{\tabcolsep}{5.5pt}
    \begin{tabular}{lcccc}
        \toprule
        Method
        & CD Avg.
        & $\Delta$
        & OOD Avg.
        & $\Delta$ \\
        \midrule

        TDA
        & 67.53 & -- & 63.89 & -- \\
        TDA + CSA
        & 69.86 & +2.33 & 65.08 & +1.19 \\
        \midrule

        BCA
        & 68.59 & -- & 64.16 & -- \\
        BCA + CSA
        & 70.91 & +2.32 & 65.47 & +1.31 \\
        \midrule

        PTA
        & 69.38 & -- & 64.45 & -- \\
        PTA + CSA
        & \textbf{72.21} & \textbf{+2.83}
        & \textbf{66.18} & \textbf{+1.73} \\
        \midrule

        CSA
        & \underline{72.00} & --
        & \underline{66.05} & -- \\
        \bottomrule
    \end{tabular}
    \caption{
\textbf{    Plug-and-play evaluation of CSA on different training-free test-time adaptation methods using the ViT-B/16 backbone.}
    }
    \label{tab:plug_and_play}
\end{table}

\begin{table}[t]
    \centering
    \small
    \setlength{\tabcolsep}{7pt}
    \begin{tabular}{lcc}
        \toprule
        Method & CD Avg. & OOD Avg. \\
        \midrule
        Cache-enhanced CLIP
        & 67.60 & 63.17 \\

        \quad + GPT-3 descriptions
        & 68.34 & 63.72 \\

        CSA w/ class-name prototype
        & 71.12 & 65.42 \\

        CSA w/ GPT-3 descriptions
        & \textbf{72.00} & \textbf{66.05} \\
        \bottomrule
    \end{tabular}
    \caption{
    Fair comparison under different textual information.
    ``Cache-enhanced CLIP + GPT-3 descriptions'' uses the same
    eight descriptions as CSA but does not perform correlation-space
    transformation. The class-name variant replaces the LLM-generated
    textual prototype with the standard hand-crafted CLIP prototype.
    }
    \label{tab:text_prompt_fairness}
\end{table}
\begin{table}[t]
    \centering
    \small
    \setlength{\tabcolsep}{9pt}
    \begin{tabular}{lcc}
        \toprule
        Description Generator & CD Avg. & OOD Avg. \\
        \midrule
        GPT-3 (\texttt{text-davinci-002})
        & 72.00 & 66.05 \\

        DeepSeek-V3
        & 71.94 & 65.98 \\

        Qwen3
        & 71.88 & 65.91 \\
        \bottomrule
    \end{tabular}
    \caption{
    Sensitivity to different LLM-based description generators.
    All generators use the same prompt templates and produce
    eight descriptions per class. The generated descriptions
    are processed using the same frozen CLIP text encoder.
    }
    \label{tab:llm_description_stability}
\end{table}

\begin{table*}[t]
\centering
\small
\setlength{\tabcolsep}{6pt}
{
\begin{tabular}{c|cccccccccc|c}
\toprule
$\alpha_{\mathrm{CSA}}$
& Aircraft & Caltech101 & Flowers102 & OxfordPets & EuroSAT
& SUN397 & UCF101 & Cars & DTD & Food101 & Avg. \\
\midrule
0.001
& 28.24 & 94.35 & 74.63 & 90.07 & 57.76
& 67.89 & 68.80 & 69.12 & 53.44 & 85.22 & 68.95 \\

0.01
& 28.21 & 93.85 & 75.67 & 91.07 & 57.93
& 67.89 & 69.80 & 69.12 & 54.07 & 85.31 & 69.29 \\

0.1
& 29.27 & 94.10 & 76.03 & 91.40 & 58.20
& 68.91 & 70.03 & 69.72 & 54.49 & 85.71 & 69.79 \\

1
& 29.81 & 94.85 & 77.55 & 92.07 & 59.04
& 69.90 & \underline{72.88} & 70.10 & 56.50 & 87.31 & 71.00 \\

5
& 30.12 & 94.89 & 78.35 & 92.15 & 61.25
& 69.85 & 72.83 & 70.19 & 56.62 & \underline{87.87} & 71.41 \\

10
& 30.83 & 94.95 & \textbf{78.94} & 92.18 & 63.51
& 70.01 & 72.77 & \textbf{70.73} & 56.50 & \textbf{87.91} & 71.83 \\

15
& \underline{30.91} & \textbf{95.29} & 78.60 & 92.15 & \textbf{64.07}
& 70.13 & 72.83 & 70.22 & \underline{56.80} & 87.61
& \underline{71.86} \\

20
& \textbf{31.13} & \underline{95.13} & 78.57 & \textbf{92.42}
& 63.77 & \textbf{70.36} & \textbf{73.36} & \underline{70.53}
& \textbf{57.15} & 87.60 & \textbf{72.00} \\

25
& 30.61 & 94.89 & \underline{78.86} & \underline{92.40}
& \underline{63.85} & \underline{70.20} & 72.85 & 70.23
& 56.74 & 87.46 & 71.81 \\
\bottomrule
\end{tabular}
}
\caption{Sensitivity analysis of the CSA coefficient
$\alpha_{\mathrm{CSA}}$ on the cross-dataset benchmark using
the ViT-B/16 backbone. The best and second-best results are
highlighted in bold and underlined, respectively.}
\label{tab:alpha_csa_sensitivity}
\end{table*}

\begin{table*}[ht]
\centering
\small
\begin{tabular}{l p{12cm}}
\toprule
\textbf{Dataset} & \textbf{Prompt Templates} \\
\midrule

ImageNet-Sketch &
\texttt{"Describe how a black and white sketch of \{\} \{\} looks like",}
\texttt{"Describe a black and white sketch of \{\} \{\}"} \\

ImageNet-Rendition &
\texttt{"Describe an art drawing of \{\} \{\}"}, 
\texttt{"Describe artwork showing \{\} \{\}"}, 
\texttt{"Describe a cartoon \{\} \{\}"}, 
\texttt{"Describe an origami of \{\} \{\}"}, 
\texttt{"Describe a deviant art photo depicting \{\} \{\}"}, 
\texttt{"Describe an embroidery of \{\} \{\}"}, 
\texttt{"Describe a graffiti art showing \{\} \{\}"}, 
\texttt{"Describe a painting of \{\} \{\}"}, 
\texttt{"Describe a sculpture of \{\} \{\}"}, 
\texttt{"Describe a black and white sketch of \{\} \{\}"}, 
\texttt{"Describe a toy \{\} \{\}"}, 
\texttt{"Describe a videogame of \{\} \{\}"} \\

Caltech101 &
\texttt{"Describe what \{\} \{\} looks like."}, 
\texttt{"What does \{\} \{\} look like."}, 
\texttt{"Describe the shapes and structures of \{\} \{\}"}, 
\texttt{"Describe the color and patterns of \{\} \{\}"} \\

Stanford Cars &
\texttt{"How can you identify \{\} \{\}"}, 
\texttt{"Description of \{\} \{\}, a type of car"}, 
\texttt{"A caption of a photo of \{\} \{\}:"}, 
\texttt{"What are the primary characteristics of \{\} \{\}?"}, 
\texttt{"Description of the exterior of \{\} \{\}"}, 
\texttt{"What are the identifying characteristics of \{\} \{\}, a type of car?"}, 
\texttt{"Describe an image of \{\} \{\}"}, 
\texttt{"What does \{\} \{\} look like?"}, 
\texttt{"Describe what \{\} \{\}, a type of car, looks like"} \\

Food101 &
\texttt{"Visually describe \{\} \{\}"}, 
\texttt{"Describe what \{\} \{\} looks like"}, 
\texttt{"Describe a photo of \{\} \{\} with distinctive visual features"}, 
\texttt{"How can you tell that the food in a photo is \{\} \{\}?"} \\

OxfordPets &
\texttt{"Describe what \{\} \{\} pet looks like"}, 
\texttt{"Visually describe \{\} \{\}, a type of pet"} \\

ImageNet-1K &
\texttt{"Describe a photo of \{\} \{\}"}, 
\texttt{"Describe what \{\} \{\} looks like"}, 
\texttt{"How can you identify \{\} \{\}?"}, 
\texttt{"What does \{\} \{\} look like?"}, 
\texttt{"Describe a photo of \{\} \{\} with distinctive visual features"}, 
\texttt{"A caption of an image of \{\} \{\}:"}, 
\texttt{"Describe the shapes and structures of \{\} \{\}"}, 
\texttt{"Describe the color and patterns of \{\} \{\}"}, 
\texttt{"Describe the overall appearance of \{\} \{\}"} \\

FGVC Aircraft &
\texttt{"Describe \{\} \{\} aircraft"} \\

DTD &
\texttt{"What does \{\} \{\} material look like? Please explain the characteristics and provide examples of where it is typically found."}, 
\texttt{"What does \{\} \{\} surface look like? Please explain the characteristics and provide examples of where it is typically found."}, 
\texttt{"What does \{\} \{\} texture look like? Please explain the characteristics and provide examples of where it is typically found."}, 
\texttt{"What does \{\} \{\} object look like? Please explain the characteristics and provide examples of where it is typically found."}, 
\texttt{"What does \{\} \{\} thing look like? Please explain the characteristics and provide examples of where it is typically found."}, 
\texttt{"What does \{\} \{\} pattern look like? Please explain the characteristics and provide examples of where it is typically found."} \\

SUN397 &
\texttt{"Describe what \{\} \{\} looks like"}, 
\texttt{"How can you identify \{\} \{\}?"}, 
\texttt{"Describe a photo of \{\} \{\} with distinctive visual features"} \\

Flowers102 &
\texttt{"What does \{\} \{\} flower look like"}, 
\texttt{"Describe the appearance of \{\} \{\}"}, 
\texttt{"A caption of an image of \{\} \{\}"}, 
\texttt{"Visually describe \{\} \{\}, a type of flower"} \\

UCF101 &
\texttt{"What does a person doing \{\} look like"}, 
\texttt{"Describe the process of \{\}"}, 
\texttt{"How does a person \{\}"} \\

EuroSAT &
\texttt{"Describe a satellite image of \{\} \{\}"}, 
\texttt{"Describe an aerial view of \{\} \{\}"}, 
\texttt{"What does \{\} \{\} look like from a satellite perspective?"}, 
\texttt{"Describe the land use type \{\} \{\} in a remote sensing image"}, 
\texttt{"How can you identify \{\} \{\} in a satellite image?"}, 
\texttt{"Describe the visual characteristics of \{\} \{\} in remote sensing imagery"} \\

\bottomrule
\end{tabular}
\caption{Prompt templates used for different datasets during the GPT generation. ``\{\}'' denotes the class name and its attribute placeholder.}
\label{tab:prompt_templates}
\end{table*}

\end{document}